%% file: main.tex
\documentclass[conference]{IEEEtran}

\usepackage{amsmath,amssymb,amsfonts,amsthm}
\usepackage{graphicx}
\usepackage{booktabs}
\usepackage{multirow}
\usepackage{cite}
\usepackage{url}
\usepackage{xcolor}
\usepackage{microtype}
\usepackage[hidelinks]{hyperref}
\usepackage{balance}
\usepackage{graphicx}
\usepackage{subcaption}
\usepackage{blindtext}

\usepackage{fancyhdr}
\fancypagestyle{IEEEtitlepagestyle}{
  \fancyhf{}
  
  \fancyhead[L]{\footnotesize Preprint. Accepted for publication at the 2027 IEEE International Conference on Computer Communications (INFOCOM).}
}

\newtheorem{proposition}{Proposition}

\begin{document}

\title{CoINA: Bridging Privacy and Performance in Multi-Domain Service Function Chain Partitioning with Communication-Native Attention}
\IEEEoverridecommandlockouts

\author{
\IEEEauthorblockN{Cyril Shih-Huan Hsu\IEEEauthorrefmark{2}}
\IEEEauthorblockA{
Informatics Institute\\
University of Amsterdam\\
1098 XH Amsterdam, The Netherlands\\
Email: c.hsu@fz-juelich.de}
\and
\IEEEauthorblockN{Chrysa Papagianni}
\IEEEauthorblockA{
Informatics Institute\\
University of Amsterdam\\
1098 XH Amsterdam, The Netherlands\\
Email: c.papagianni@uva.nl}
\thanks{\IEEEauthorrefmark{2}Cyril Shih-Huan Hsu is now with the Jülich Supercomputing Centre (JSC), Forschungszentrum Jülich GmbH, 52428 Jülich, Germany.}}

\maketitle


\begin{abstract}
Service function chain partitioning (SFCP) is a fundamental orchestration problem in multi-domain 6G networks. High-quality deployment strategies are easiest to find with full visibility into each domain's detailed information, including real-time resource utilization, topology, and local policies. However, domains are independently operated and, due to business confidentiality and administrative autonomy, do not disclose this information to external orchestrators. Orchestrators must therefore operate on coarse or aggregated information, which creates partial observability and often leads to suboptimal decisions. Existing multi-agent reinforcement learning approaches learn from limited observations, while Split Learning (SL) transforms private states into intermediate features. Nevertheless, a performance gap remains under limited information exchange, and split representations may still be vulnerable to reconstruction attacks. We propose Communication-Native Attention (CoINA), a privacy-preserving framework that distributes cross-attention computation between the orchestrator and participating domains. Each domain locally extracts request-conditioned information, while the orchestrator receives only the resulting attention logits for decision-making. By baking communication directly into the neural architecture, CoINA preserves decision-relevant information without exposing private domain states. Experiments on real-world topologies show that CoINA achieves performance close to the full-information reference while substantially improving resistance against private-information reconstruction attacks, effectively balancing orchestration accuracy and privacy in multi-domain 6G networks.
\end{abstract}


\input{sections/01_introduction}
\input{sections/02_related_work}
\input{sections/03_system_model}
\input{sections/04_method}
\input{sections/05_evaluation}
\input{sections/06_conclusion}
\vspace{2mm}
\section*{Acknowledgment}
This research was partially funded by the Dutch 6G flagship project Future Network Services (FNS). The authors gratefully acknowledge the computing time granted by the John von Neumann Institute for Computing (NIC) and provided on the supercomputer JURECA at Jülich Supercomputing Centre.
\vspace{2mm}

\bibliographystyle{IEEEtran}
\bibliography{references}

\end{document}

%% file: sections/01_introduction.tex
\section{Introduction}
\label{sec:introduction}

Network softwarization plays a central role in beyond-5G and 6G systems, where heterogeneous infrastructures must support services with diverse resource and quality-of-service requirements. Network Functions Virtualization (NFV) decouples network functions from dedicated hardware and enables their deployment over virtualized computing, storage, and networking resources~\cite{etsi2024nfvmano}. Service Function Chaining (SFC) composes these functions into an ordered sequence through which network traffic is processed~\cite{halpern2015sfc,bhamare2016survey}. When an SFC spans multiple administrative domains, an orchestrator must partition the chain by assigning its Virtualized Network Functions (VNFs) to the available domains, subject to resource constraints and end-to-end Service Level Objectives (SLOs)~\cite{dietrich2017nestor,hsu2026sdac}. This Service Function Chain Partitioning (SFCP) problem is combinatorial and dependent on the domains' state, as each decision must account for the current infrastructure state and dynamically changing service requests.

The quality of an SFCP decision strongly depends on the information available to the orchestrator. With detailed knowledge of each domain's topology, node-level resource availability, and local placement constraints, the orchestrator can identify assignments that use resources efficiently and avoid infeasible deployments. In practice, however, multi-domain infrastructures are operated by independent stakeholders that retain administrative autonomy and typically restrict the disclosure of internal topology, detailed infrastructure state, and operational policies to an external orchestrator~\cite{dietrich2017nestor,pentelas2023marl}. The orchestrator must instead rely on coarse indicators, such as aggregated available capacity, which conceal resource fragmentation and other local conditions that directly affect whether an SFC segment can be embedded successfully~\cite{pentelas2023marl,hsu2026sdac}.
This limited visibility creates a fundamental trade-off between orchestration performance and domain confidentiality. Sharing more detailed infrastructure-state information can reduce the orchestrator’s uncertainty and support better partitioning decisions, but at the cost of greater disclosure of commercially sensitive information.
Restricting the information shared with the orchestrator protects domain confidentiality, but introduces partial observability and can significantly degrade service acceptance and resource utilization. Therefore, the central challenge is not merely to optimize SFCP under incomplete information, but to determine how domains can communicate enough decision-relevant information to support effective orchestration without revealing their underlying private states.

Existing approaches do not fully resolve this trade-off.
Centralized methods commonly rely on aggregated domain information to preserve administrative autonomy. Although such abstractions avoid direct disclosure of private infrastructure states, they conceal node-level resource fragmentation and other local conditions that are critical for accurate partitioning~\cite{leivadeas2013ils,dietrich2017nestor,hsu2026sdac}.
Multi-Agent Reinforcement Learning (MARL) supports decentralized decision-making using local observations and limited inter-agent communication, yet the information available to each agent remains incomplete, leaving a performance gap relative to centralized full-information policies~\cite{pentelas2023marl, dalgkitsis2021schema}. Split Learning (SL) offers a potential alternative for privacy-aware SFCP by keeping the initial part of a neural model within each domain and sharing only intermediate representations with the orchestrator~\cite{vepakomma2018split}. Although this avoids directly transmitting raw states, the exchanged embeddings are typically generic transformations of the complete private input. They may contain more information than is necessary for the current decision and can remain vulnerable to reconstruction attacks~\cite{pasquini2021tiger,xu2024fora}. More broadly, existing methods typically treat privacy concerns for inter-domain communication as external constraints on the learning architecture, rather than as integral parts of the system.

We argue that this separation is a key limitation. In SFCP, the most useful information from a domain depends on the incoming SFC request. For example, depending on the resource demands of the VNFs, the orchestrator may need to know not only a domain’s total available capacity, but also how that capacity is distributed across its nodes. Similarly, the position of each VNF in the chain and the request’s SLOs influence the suitability of assigning it to a particular domain. Communicating the same request-independent domain representation for every SFC request can be suboptimal from both privacy and decision-making perspectives. Such a representation may disclose information that is irrelevant to the current request, while failing to emphasize the particular local conditions needed for the current partitioning decision. A privacy-aware architecture should instead allow each domain to selectively expose information according to the request being evaluated.


To address this challenge, we propose \emph{Communication-Native
Attention} (CoINA)\footnote{A reference implementation is at \url{https://github.com/cyrilhsu/CoINA}.}, a distributed learning framework that embeds
information exchange directly into the neural architecture by
distributing cross-attention computation~\cite{vaswani2017attention}
across the central orchestrator and the participating domains. The orchestrator represents the incoming SFC as a sequence of request tokens, while each domain retains its detailed infrastructure state locally. Using the request representation, every domain evaluates the request tokens against its infrastructure state and returns only the resulting request-conditioned attention logits. The orchestrator then combines these to derive coordinated VNF-to-domain assignments. Detailed infrastructure information, such as node-level resource availability and internal topology, never needs to be directly disclosed.

This design enables request-conditioned information exchange between each domain and the orchestrator. Conventional aggregation summarizes the infrastructure state independently of the request, whereas CoINA extracts information relevant to the particular SFC under consideration. Similarly, unlike standard split representations, the communicated output is produced through an explicit interaction between the request and the private domain state rather than through a generic encoding of the state alone. Information exchange is therefore not an auxiliary mechanism added on top of the policy; it is an integral part of how the policy obtains domain knowledge.
This allows CoINA to retain the decision quality associated with detailed domain visibility while avoiding the direct transmission of private domain states or high-dimensional representations. 

The main contributions of this work are as follows.
\begin{itemize}
    \item We frame privacy-aware multi-domain SFCP as a problem of balancing the decision utility of exchanged information against the exposure of private domain states. This perspective highlights the limitations of both coarse, request-independent abstractions and detailed infrastructure disclosure. 

    \item We introduce CoINA, a communication-native neural architecture that distributes cross-attention computation across the orchestrator and participating infrastructure domains. Each domain locally derives request-conditioned information from its private state, while the orchestrator receives only the attention logits required for partitioning.

    \item We evaluate both orchestration performance and resistance to private-state reconstruction attacks. 
    The results show that CoINA approaches the service acceptance performance of a full-visibility reference, outperforms coarse-observation and auction-based baselines, 
    and provides stronger resistance to reconstruction attacks than the evaluated split-learning variants.
\end{itemize}

The remainder of this paper is organized as follows. Section~\ref{sec:related} reviews multi-domain SFCP and privacy-preserving communication. Section~\ref{sec:system} presents the system model and problem formulation. Section~\ref{sec:method} introduces the CoINA architecture and its distributed communication protocol. Section~\ref{sec:evaluation} describes the experimental methodology and presents the evaluation results. Finally, Section~\ref{sec:conclusion} concludes the paper.

%% file: sections/02_related_work.tex
\section{Related Work}
\label{sec:related}


\subsection{Multi-Domain SFC Partitioning}

Early SFCP solutions formulate partitioning and embedding as integer programs or employ meta-heuristics to obtain high-quality assignments under resource and QoS constraints. Representative examples include Nestor, which decomposes multi-provider service embedding into inter-domain partitioning and intra-domain mapping, and Iterated Local Search (ILS), which efficiently explores candidate request partitions~\cite{dietrich2017nestor,leivadeas2013ils}. Although effective for individual requests, such approaches face combinatorial scalability limits and generally optimize short-term placement objectives without accounting for the effect of current allocations on future arrivals. Deep reinforcement learning amortizes this optimization cost and can directly maximize long-term service acceptance. Decentralized MARL further improves scalability by assigning decisions to multiple cooperating agents, although coordination commonly requires sequential actions or explicit cross-agent communication~\cite{pentelas2023marl}. Transformer-based methods have recently been applied to SFC placement, including D3T, which combines DDQN with a Decision Transformer, and Alpha-SFC, which integrates a graph Transformer with Monte Carlo Tree Search for online embedding~\cite{wu2023d3t,reilly2026alpha}. Closely related to this work, SDAC processes the ordered SFC as a token sequence and uses self-attention within an actor--critic framework to produce coordinated VNF assignments in parallel while optimizing long-term acceptance~\cite{hsu2026sdac}.  
A recent work proposed SRLFP~\cite{WANG2026112131}, an MARL framework built upon SDAC, extending the optimization objective to consider fairness and deployment cost.
Nevertheless, these methods primarily reason over centralized or predefined substrate representations. Sequence-aware coordination among VNFs therefore does not address the complementary problem of obtaining sufficiently informative domain knowledge without exposing private infrastructure states.

\subsection{Privacy-Preserving Communication}
A common way to preserve administrative autonomy in multi-domain orchestration is to replace detailed infrastructure states with fixed abstractions, such as total available CPU or bandwidth~\cite{dietrich2017nestor,hsu2026sdac}. These aggregates reduce communication and avoid direct disclosure of node-level information, but they conceal some critical details such as resource fragmentation, topology, and local admission conditions that determine whether a proposed partition can actually be embedded. Thus, these types of partial observability often lead to an inevitable performance gap.

Decentralized and federated learning offer another means of retaining information locally. Cooperative MARL agents can make domain-level decisions using local observations and limited cross-agent messages~\cite{pentelas2023marl, dalgkitsis2021schema}, while MetaFedDRL combines meta-learning and asynchronous federated reinforcement learning to adapt SFC deployment policies without centralizing domain data~\cite{kong2025metafed}. Such methods reduce direct state disclosure, but their exchanged actions, gradients, or model parameters are intended primarily for policy coordination and training. They do not provide the orchestrator with request-time, selectively extracted information about the current hidden substrate state.

Split Learning (SL) moves part of the neural computation into the data-holding domain and communicates only an intermediate representation, often referred to as smashed data~\cite{vepakomma2018split}. Avoiding raw-state transmission, however, is not itself a privacy guarantee: inference attacks against SL have shown that an honest-but-curious or malicious server may reconstruct private inputs from intermediate activations, and recent feature-oriented attacks operate with limited knowledge of the client model~\cite{pasquini2021tiger,xu2024fora}. Generic MARL research has meanwhile developed differentiable communication channels, attention-based message targeting, and information-bottleneck objectives that learn compact messages from downstream rewards~\cite{foerster2016dial,das2019tarmac,wang2020imac}. What remains missing in multi-domain SFCP is a communication mechanism that directly conditions each domain's disclosure on the current ordered SFC request. CoINA fills this gap by computing request-conditioned attention locally over private domain state and exposing only the resulting decision-oriented attention outputs to the orchestrator.

Taken together, existing approaches address either sequence-aware orchestration or privacy-preserving decentralization, but rarely integrate them within a unified coordination mechanism. Attention-based SFCP methods typically operate over centralized or predefined substrate representations, whereas decentralized methods exchange locally derived actions, bids, or messages without explicitly modeling the joint dependencies among the ordered VNFs and the participating domains. CoINA brings together the best of both worlds by distributing attention across functionally distinct orchestration entities. This enables request-conditioned domain information to be coordinated holistically across both SFC positions and domains, while avoiding direct exposure of detailed infrastructure states.

%% file: sections/03_system_model.tex






\section{System Model and Problem Formulation}
\label{sec:system}

\subsection{Multi-Domain Substrate and SFC Requests}

Following the NFV-MANO architecture, we consider a logically
centralized Network Functions Virtualization Orchestrator (NFVO)
that coordinates service deployment across independently operated
domains~\cite{etsi2024nfvmano}. The multi-domain substrate network is represented
by a graph
\begin{equation}
    G_s=(V_s,E_s),
\end{equation}
where \(V_s=\{1,\ldots,m\}\) is the set of administrative domains
and \(E_s\) is the set of inter-domain links. Each domain
\(u\in V_s\) is managed by a local Virtual Infrastructure Manager
(VIM) and contains a set of compute nodes \(\mathcal{N}_u\).

Let \(c_{u,j,r}(t)\) denote the remaining capacity of resource type
\(r\in\mathcal{R}\) at node \(j\in\mathcal{N}_u\) at time \(t\).
The experiments consider CPU resources, i.e.,
\(\lvert\mathcal{R}\rvert=1\), while the formulation supports
multiple resource types. Each inter-domain link \(l\in E_s\) has
remaining bandwidth \(B_l(t)\) and latency \(L_l\). We denote by
\(\mathcal{P}(u,u')\) the path used between domains \(u\) and \(u'\),
and define its latency as
\begin{equation}
    L_{u,u'}=\sum_{l\in\mathcal{P}(u,u')}L_l,
    \qquad L_{u,u}=0.
\end{equation}

SFC requests arrive sequentially. Request \(q_t\) is represented
using the notation of~\cite{hsu2026sdac} as
\begin{equation}
 q_t =
 \left(
 G_v^t,t_{\mathrm{arr}}^t,t_{\Delta}^t,
 L_{\mathrm{SLA}}^t,\mathrm{src}^t,\mathrm{dst}^t
 \right),
\end{equation}
where \(G_v^t=(V_v^t,E_v^t)\) is an ordered linear SFC graph,
\(t_{\mathrm{arr}}^t\) is its arrival time, \(t_{\Delta}^t\) is
its lifetime, and \(L_{\mathrm{SLA}}^t\) is its end-to-end latency
requirement. Each VNF \(v\in V_v^t\) has resource-demand vector
\(\mathbf{D}_v^t=[D_{v,r}^t]_{r\in\mathcal R}\), while each virtual
link \(e\in E_v^t\) has bandwidth demand \(D_e^t\).

The source and destination are modeled as auxiliary zero-demand
VNFs \(v_0=\mathrm{src}^t\) and
\(v_{n_t+1}=\mathrm{dst}^t\), where
\(n_t=\lvert V_v^t\rvert\). Their domain assignments are fixed,
whereas the NFVO determines the domains of
\(v_1,\ldots,v_{n_t}\). After partitioning, each VIM performs the
fine-grained embedding of its assigned VNFs onto local compute
nodes. Resources are released when the corresponding service
lifetime expires.

\subsection{Information and Communication Model}

Let \(\mathbf S_u(t)\in\mathcal S_u\) denote the detailed
infrastructure state privately maintained by domain \(u\). The
state space \(\mathcal S_u\) may differ across domains because
their resource types, monitoring features, and internal dimensions
need not be homogeneous. Domain \(u\) first applies its own
preprocessing and normalization operation,
\begin{equation}
    \widetilde{\mathbf S}_u(t)
    =
    \operatorname{Norm}_u
    \left(\mathbf S_u(t)\right),
    \label{eq:domain_normalization}
\end{equation}
and then produces a private state token
\begin{equation}
    \mathbf k_u(t)
    =
    \mathcal E_{\phi_u}
    \left(\widetilde{\mathbf S}_u(t)\right)
    \in\mathbb R^{d_{k,u}}.
    \label{eq:domain_state_token}
\end{equation}
The encoder \(\mathcal E_{\phi_u}\), its input and latent
dimensions, and its parameters are specific to domain \(u\).
Both \(\mathbf S_u(t)\) and \(\mathbf k_u(t)\) remain local.
For request \(q_t\), let
\(\mathbf R_t=[\mathbf r_1^t,\ldots,\mathbf r_{n_t}^t]^\top\)
denote the ordered VNF-feature matrix, where
\(n_t=|V_v^t|\). The NFVO derives the query matrix
\(\mathbf Q_t=[\mathbf q_1^t,\ldots,\mathbf q_{n_t}^t]^\top
\in\mathbb R^{n_t\times d_q}\) and distributes it to the
participating domains. Domain \(u\) applies its local scoring
function \(\Gamma_{\psi_u}\) to every query and returns
\begin{equation}
    \boldsymbol{\lambda}_u(t)
    =
    \left[
      \Gamma_{\psi_u}\left(\mathbf q_i^t,\mathbf k_u(t)\right)
    \right]_{i=1}^{n_t}
    \in\mathbb R^{n_t}.
    \label{eq:domain_logit_vector}
\end{equation}
Thus, one scalar compatibility logit is disclosed for each
request-token--domain pair; the private state token itself is not
transmitted.
After collecting all responses, the NFVO forms
\begin{equation}
    \boldsymbol{\Lambda}_t
    =
    [\boldsymbol{\lambda}_1(t),\ldots,
      \boldsymbol{\lambda}_m(t)]
    \in\mathbb R^{n_t\times m},
    \label{eq:communication_logit_matrix}
\end{equation}
where \(m=|V_s|\). The information available for centralized
decision-making is therefore
\begin{equation}
    \mathbf o_t
    =
    \left(\mathbf R_t,G_s,\boldsymbol{\Lambda}_t\right),
    \label{eq:orchestrator_observation}
\end{equation}
rather than the inaccessible global state
\(\left(\mathbf R_t,G_s,
\{\mathbf S_u(t)\}_{u\in V_s}\right)\).

Communication occurs once per request. The NFVO sends
\(n_t d_q\) query scalars to each domain, while each domain
returns \(n_t\) state-dependent logits. The aggregate payload is
\begin{equation}
    C_t^{\mathrm{down}}=mn_td_q,
    \qquad
    C_t^{\mathrm{up}}=mn_t,
    \label{eq:communication_cost}
\end{equation}
real-valued scalars, excluding protocol headers. With a
\(b\)-bit scalar representation, the privacy-sensitive uplink
payload is \(bmn_t\) bits per request.

\subsection{Partitioning Objective}

The NFVO assigns every VNF \(v\in V_v^t\) to one domain using the
binary decision variable
\begin{equation}
x_{v,u}(t) =
\begin{cases}
1, & \text{if VNF $v$ is assigned to domain $u$},\\
0, & \text{otherwise},
\end{cases}
\label{eq:assignment}
\end{equation}
where
\(\sum_{u\in V_s} x_{v,u}(t) = 1.\)
Although the NFVO chooses only \(x_{v,u}(t)\), the assigned VNFs
must be embeddable onto the private nodes of each domain. We define
the local feasibility indicator \(\Phi_u(t)\) such that
\(\Phi_u(t)=1\) if and only if there exist local placement variables
\(z_{v,j}^{u}(t)\in\{0,1\}\) satisfying
\begin{equation}
\begin{aligned}
 \sum_{j\in\mathcal N_u}z_{v,j}^{u}(t)
     &=x_{v,u}(t),
     &&\forall v\in V_v^t,\\
 \sum_{v\in V_v^t}D_{v,r}^t z_{v,j}^{u}(t)
     &\leq c_{u,j,r}(t),
     &&\forall j\in\mathcal N_u,\ r\in\mathcal R.
\end{aligned}
\label{eq:local_feasibility}
\end{equation}
This condition captures node-level resource fragmentation: an
assignment may satisfy an aggregate capacity bound while still
being impossible to embed locally.

For each virtual link \(e=(v,w)\), let \(y_{e,l}(t)\in\{0,1\}\)
indicate whether physical link \(l\) belongs to the path between
the domains assigned to \(v\) and \(w\). 
We denote the complete set of VNF-to-domain assignments for
request \(q_t\) by
\(\mathbf{x}_t=\{x_{v,u}(t)\}_{v\in V_v^t,\,u\in V_s}\).
The variable \(y_{e,l}(t)\) is induced by \(\mathbf{x}_t\) and the predefined
routing policy, rather than independently optimized. The bandwidth
constraints are
\begin{equation}
    \sum_{e\in E_v^t} D_e^t y_{e,l}(t)
    \leq B_l(t),
    \quad \forall l\in E_s,
    \label{eq:bandwidth_constraint}
\end{equation}
and the end-to-end latency is
\begin{equation}
    L_{\mathrm{e2e}}^t(\mathbf{x}_t)
    =
    \sum_{e\in E_v^t}
    \sum_{l\in E_s}
    L_l\, y_{e,l}(t),
    \label{eq:e2e_latency}
\end{equation}
which must satisfy
\begin{equation}
    L_{\mathrm{e2e}}^t(\mathbf{x}_t)
    \leq L_{\mathrm{SLA}}^t.
    \label{eq:latency_constraint}
\end{equation}

Let \(\delta_t(\mathbf{x}_t)=1\) if
\eqref{eq:assignment}--\eqref{eq:latency_constraint} are satisfied
and all local VIMs successfully embed their assigned VNFs;
otherwise, \(\delta_t(\mathbf{x}_t)=0\). The objective is to learn
a policy \(\pi\), operating only on the communicated observation
\(\mathbf{o}_t\), that maximizes the long-term service acceptance
rate:
\begin{equation}
 \max_{\pi}\;
 J(\pi)
 =
 \liminf_{T\rightarrow\infty}
 \frac{1}{T}
 \mathbb{E}_{\pi}
 \left[
     \sum_{t=1}^{T}
     \delta_t(\mathbf{x}_t)
 \right],
 \quad
 \mathbf{x}_t\sim\pi(\cdot\mid\mathbf{o}_t).
 \label{eq:objective}
\end{equation}

Note that disclosure is constrained architecturally through
\eqref{eq:domain_logit_vector}, which allows only one scalar logit. Privacy is evaluated empirically through reconstruction attacks in Section~\ref{sec:evaluation}.
The key notation used in this paper is summarized in Table~\ref{tab:notation}.

\begin{table}[t]
    \centering
    \caption{Summary of key notation.}
    \label{tab:notation}
    \footnotesize
    \setlength{\tabcolsep}{3pt}
    \begin{tabular}{p{0.22\columnwidth}p{0.70\columnwidth}}
        \hline
        \textbf{Symbol} & \textbf{Description} \\
        \hline
        \(V_s, E_s\)
        & Sets of domains and inter-domain links. \\

        \(\mathcal N_u\)
        & Set of compute nodes in domain \(u\). \\

        \(q_t, V_v^t, E_v^t\)
        & SFC request at time \(t\), its VNFs, and virtual links. \\

        \(n_t, m\)
        & Numbers of VNFs in \(q_t\) and participating domains. \\

        \(\mathbf S_u(t)\)
        & Private node-level state of domain \(u\). \\

        \(\widetilde{\mathbf S}_u(t)\)
        & Locally normalized private state of domain \(u\). \\

        \(\mathcal E_{\phi_u}\)
        & Domain-specific private-state encoder. \\

        \(\mathbf k_u(t)\)
        & Private state token produced by domain \(u\). \\

        \(\mathbf R_t, \mathbf Q_t\)
        & Request-feature and NFVO-generated query matrix. \\

        \(\Gamma_{\psi_u}\)
        & Domain-specific request--state scoring function. \\

        \(\lambda_{i,u}(t)\)
        & Scalar compatibility logit for VNF \(v_i\) and domain \(u\). \\

        \(\boldsymbol{\Lambda}_t\)
        & Matrix of returned compatibility logits. \\

        \(\mathbf V\)
        & Trainable, state-independent value matrix at the NFVO. \\

        \(\mathbf c_i(t)\)
        & Communication context generated for VNF \(v_i\). \\

        \(x_{v,u}(t)\)
        & Binary VNF-to-domain assignment variable. \\

        \(\mathbf x_t\)
        & Complete partitioning assignment for request \(q_t\). \\

        \(\delta_t(\mathbf x_t)\)
        & Request-acceptance indicator. \\
        \hline
    \end{tabular}
    \vspace{-3mm}
\end{table}

%% file: sections/04_method.tex
\section{Communication-Native Attention}
\label{sec:method}
\begin{figure*}[ht]
    \centering
    \includegraphics[trim=5pt 30pt 5pt 60pt, clip,width=2.0\columnwidth]{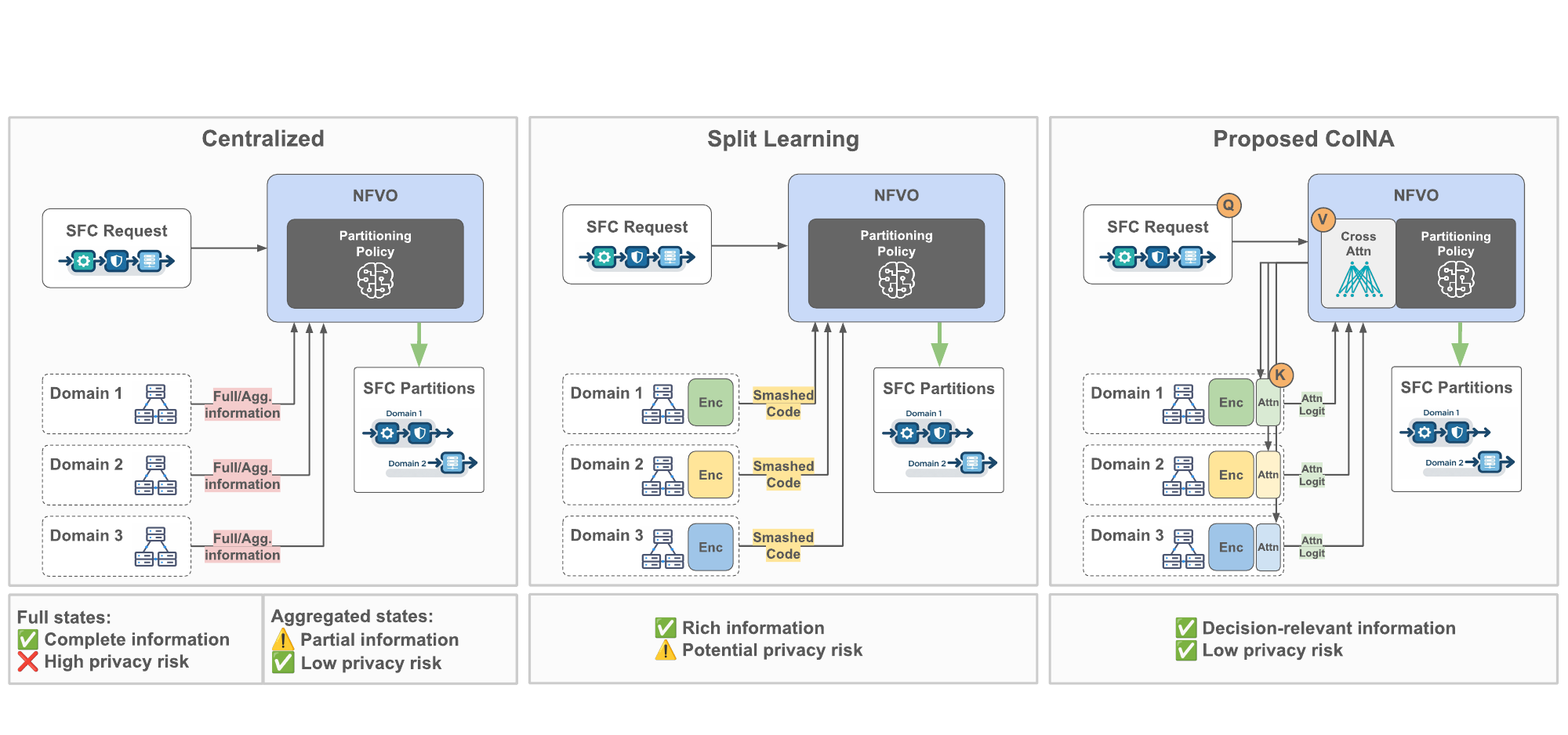}
    \caption{Comparison of information sharing in multi-domain
SFCP. Centralized orchestration trades privacy for visibility,
while split learning shares potentially reconstructable smashed
features. CoINA distributes cross-attention across the relevant
information providers: the SFC request supplies the information
encoded into \(Q\), each domain supplies the private substrate
information encoded into \(K\), and the NFVO maintains the
trainable \(V\). Domains return only request-conditioned
attention logits.}
    \label{fig:architecture_comparison}
    \vspace{-2mm}
\end{figure*}
\subsection{Framework Overview}
CoINA combines a novel communication-native attention layer
with the sequence-aware actor--critic architecture introduced in~\cite{hsu2026sdac}. The two components serve complementary
purposes. The communication-native layer couples each ordered SFC
request token with the current private state of every domain,
thereby obtaining request-conditioned substrate information.
The subsequent self-attention actor processes the resulting substrate-informed SFC token sequence and produces all VNF-to-domain assignments jointly and in parallel.

For an arriving request \(q_t\), the NFVO first encodes its VNFs
as an ordered sequence of query tokens. These queries are sent to
the participating domains. Each domain independently (i) encodes its
private infrastructure state and (ii) evaluates every request token
using a domain-local \textit{scoring module}. Only the resulting scalar
attention logits are returned to the NFVO. The NFVO normalizes
the logits across domains and combines trainable domain-value
vectors to obtain one communication context per VNF. These
contexts are fused with the original request tokens and passed to
the SDAC self-attention actor--critic. At no point are raw domain
states, local state encodings, or state-dependent value vectors
transmitted to the NFVO.

\begin{figure}[h]
    \centering
    \includegraphics[width=0.95\columnwidth]{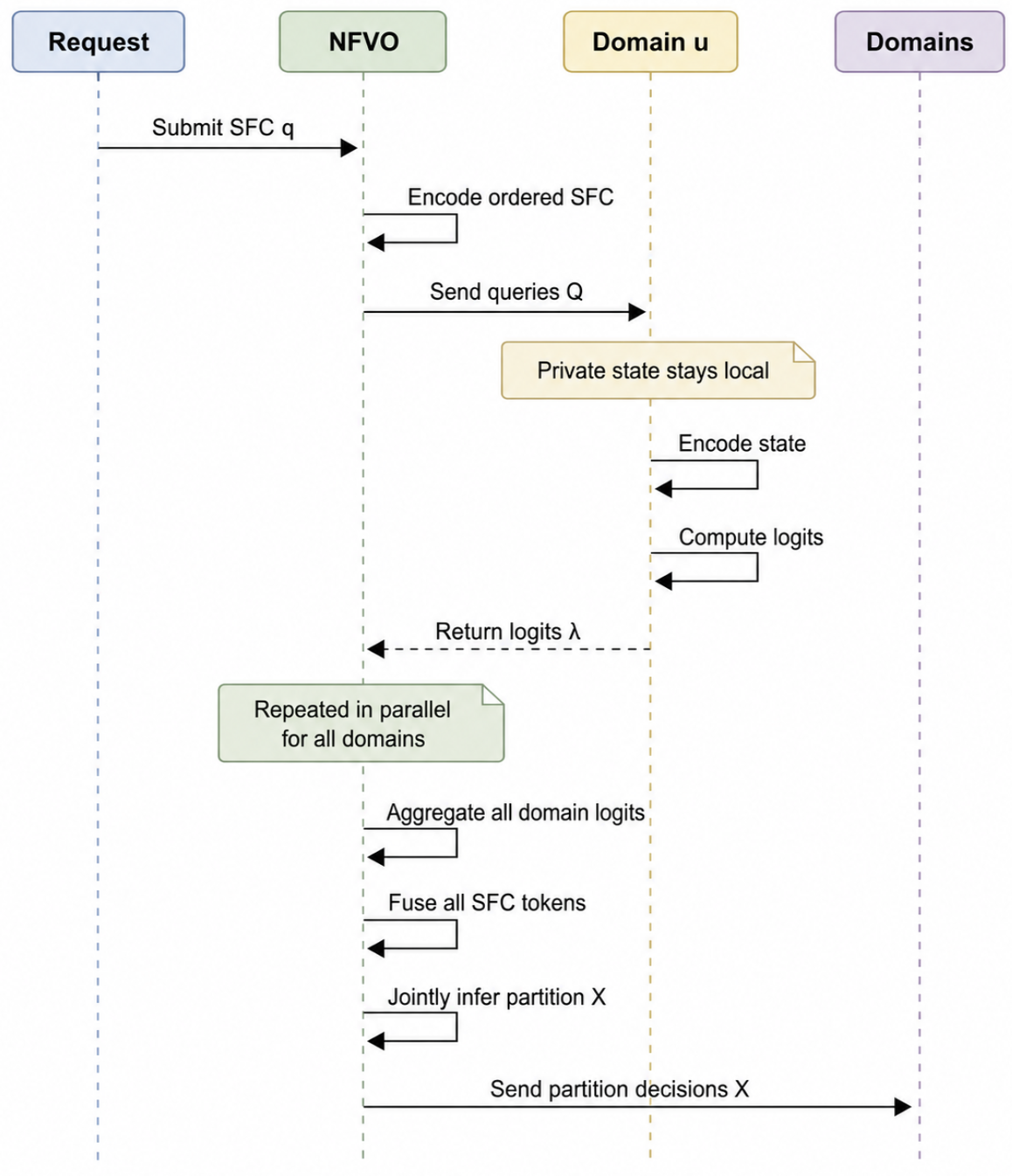}
    \caption{CoINA execution flow. For clarity, only one representative domain is shown. All domains process the request queries in parallel and return scalar compatibility logits. 
    }
    \label{fig:sequence}
    \vspace{-3mm}
\end{figure}

Notably, CoINA provides no formal privacy guarantee; its state-dependent
logits may still disclose information over repeated observations.
We therefore evaluate private-state reconstruction empirically in
Section~\ref{subsec:privacy_performance}.
Fig.~\ref{fig:architecture_comparison} illustrates the architectural comparison of centralized orchestration, SL, and the proposed CoINA; Fig.~\ref{fig:sequence} details CoINA's execution flow.

\subsection{Domain-Local Communication Modules}

The private state \(\mathbf S_u(t)\), its normalized form
\(\widetilde{\mathbf S}_u(t)\), and the encoded state token
\(\mathbf k_u(t)\) are defined in
Eqs.~\eqref{eq:domain_normalization} and
\eqref{eq:domain_state_token}. Unlike approaches that impose a
shared state representation, CoINA assigns every domain an
independently parameterized encoder \(\mathcal E_{\phi_u}\).
Its architecture, input dimension, and latent dimension
\(d_{k,u}\) may therefore be adapted to that domain's internal
state. In our implementation, \(\mathcal E_{\phi_u}\) is a Multi-Layer Perceptron (MLP) whose input contains the complete node-level resource vector of domain \(u\). This enables the local model to capture resource fragmentation and node heterogeneity that are hidden by aggregate capacity indicators.

The complete private communication module is
\begin{equation}
    \mathcal C_u
    =
    \left(\mathcal E_{\phi_u},\Gamma_{\psi_u}\right),
\end{equation}
where \(\Gamma_{\psi_u}\) maps a request query and the local state
token to a scalar logit. Neither component is shared
across domains, and no requirement is imposed on the dimension
\(d_{k,u}\), since only the scalar output of
\(\Gamma_{\psi_u}\) crosses the domain boundary.

\subsection{Communication-Native Attention}
Let \(\mathbf r_i^t\) be the feature vector of VNF \(v_i\). The
NFVO embeds it and adds its positional encoding:
\begin{equation}
    \widehat{\mathbf r}_i^t
    =
    f_{\mathrm{req}}(\mathbf r_i^t)+\mathbf p_i
    \in\mathbb R^{d_h}.
    \label{eq:request_embedding}
\end{equation}
CoINA follows a Pre-Norm design~\cite{xiong2020layer}; the query is generated from the
normalized residual stream,
\begin{equation}
    \mathbf q_i^t
    =
    f_Q\!\left(
      \operatorname{LN}
      \left(\widehat{\mathbf r}_i^t\right)
    \right)
    \in\mathbb R^{d_q},
    \label{eq:prenorm_query}
\end{equation}
where \(\operatorname{LN}(\cdot)\) denotes layer normalization.
Stacking these queries gives the matrix \(\mathbf Q_t\) used in
Section~\ref{sec:system}.

Domain \(u\) evaluates each query jointly with its private state
token. CoINA permits a domain-specific compatibility function
rather than restricting the interaction to a scaled dot product:
\begin{equation}
    \lambda_{i,u}(t)
    =
    \Gamma_{\psi_u}
    \left(\mathbf q_i^t,\mathbf k_u(t)\right)
    \in\mathbb R.
    \label{eq:communication_logit_general}
\end{equation}
We instantiate \(\Gamma_{\psi_u}\) as an MLP with two hidden layers:
\begin{equation}
\begin{aligned}
\mathbf h_{i,u}(t)
&=
\operatorname{ReLU}\!\left(
\mathbf W_{1,u}[\mathbf q_i^t;\mathbf k_u(t)]
+\mathbf b_{1,u}
\right),\\\
\lambda_{i,u}(t)
&=
\mathbf w_{3,u}^{\top}
\operatorname{ReLU}\!\left(
\mathbf W_{2,u}\mathbf h_{i,u}(t)
+\mathbf b_{2,u}
\right)
+b_{3,u}.
\end{aligned}
\label{eq:communication_logit}
\end{equation}
Alternative scoring functions~\cite{luong-etal-2015-effective} are evaluated in Section~\ref{subsec:ablation}. Applying
Eq.~\eqref{eq:communication_logit_general} to all request queries
produces the communicated vector
\(\boldsymbol{\lambda}_u(t)\) in
Eq.~\eqref{eq:domain_logit_vector}; collecting the domain vectors
produces \(\boldsymbol{\Lambda}_t\) in
Eq.~\eqref{eq:communication_logit_matrix}.

After collecting the logits, the NFVO applies standard softmax normalization and value aggregation. The key difference
from conventional cross-attention is that the values are not
private-state projections. Instead, the NFVO maintains
\begin{equation}
    \mathbf V
    =
    [\mathbf v_1,\ldots,\mathbf v_m]^\top
    \in\mathbb R^{m\times d_v},
    \label{eq:trainable_values}
\end{equation}
where \(\mathbf v_u\) is a trainable, state-independent value
associated with domain \(u\). For the \(i\)-th request token, let
\(\boldsymbol{\alpha}_i(t)
=\operatorname{softmax}_u(\boldsymbol{\lambda}_i(t))\). Its
communication context is
\begin{equation}
    \mathbf c_i(t)
    =
    \boldsymbol{\alpha}_i(t)^\top\mathbf V
    \in\mathbb R^{d_v},
    \label{eq:communication_context}
\end{equation}
and the Pre-Norm cross-attention residual is
\begin{equation}
    \widetilde{\mathbf z}_i(t)
    =
    \widehat{\mathbf r}_i^t
    +
    \mathbf W_O\mathbf c_i(t),
    \label{eq:cona_attention_residual}
\end{equation}
where \(\mathbf W_O\in\mathbb R^{d_h\times d_v}\). Following the
cross-attention layer used in our implementation, the
standard feed-forward network ($\operatorname{FFN}$) residual produces 
\begin{equation}
    \mathbf z_i^{(0)}(t)
    =
    \widetilde{\mathbf z}_i(t)
    +
    \operatorname{FFN}
    \left(
      \operatorname{LN}
      \left(\widetilde{\mathbf z}_i(t)\right)
    \right).
    \label{eq:cona_ffn}
\end{equation}
The internal FFN computation is standard; thus omitted here.

CoINA resembles cross-attention but differs in three fundamental
ways: (i) the request queries and private key-like state
representations reside at different administrative entities; (ii) each domain may independently choose its compatibility
function; and (iii) the values are state-independent parameters held
at the NFVO. A direct split implementation of conventional
cross-attention would require each domain to transmit a
high-dimensional state-dependent value or attention output. Such
a representation provides an attack surface similar to smashed
data in SL. CoINA instead communicates only one scalar
compatibility score per request-token--domain pair.
In Section~\ref{subsec:trainable_value_expressiveness}, we show that, under suitable conditions, this design preserves the output-level expressiveness of conventional attention with state-dependent value projections.


\subsection{Sequence-Aware Partitioning Policy}

The fused tokens
\(\mathbf Z_t^{(0)}=
[\mathbf z_1^{(0)}(t),\ldots,
 \mathbf z_{n_t}^{(0)}(t)]^\top\)
are processed by the actor similar to that in~\cite{hsu2026sdac}:
\begin{equation}
    \mathbf Z_t
    =
    \operatorname{TrEnc}_{\theta}
    \left(\mathbf Z_t^{(0)}\right).
    \label{eq:sequence_encoder}
\end{equation}
This stage models inter-VNF dependencies and generates all
assignments jointly. Let \(\mathbf z_i(t)\) be the \(i\)-th row
of \(\mathbf Z_t\). The standard action head outputs
\(\boldsymbol{\beta}_i(t)=
 f_{\mathrm{act}}(\mathbf z_i(t))\in\mathbb R^m\).
A softmax relaxation is used during training, while inference
selects \(\arg\max_u\beta_{i,u}(t)\). The communication logits
\(\lambda_{i,u}(t)\) are therefore request-conditioned domain
signals, not the final partitioning actions.
\subsection{Actor--Critic Training}
At decision epoch \(t\), the policy observes
\(\mathbf o_t=(\mathbf R_t,\mathcal G_s,\boldsymbol{\Lambda}_t)\),
as defined in Eq.~\eqref{eq:orchestrator_observation}, and
selects the joint VNF-to-domain assignment
\(\mathbf x_t=\{x_{v,u}(t)\}\). During training, the actor
produces a row-wise softmax relaxation of the assignment,
whereas inference assigns each VNF to the domain with the
largest action logit. After the local VIMs attempt to embed the
resulting partitions, the environment returns
\(r_t=\delta_t(\mathbf x_t)\), i.e., a unit reward if the
request is successfully accepted and zero otherwise. It then
updates the substrate resources according to allocations,
arrivals, and departures, and generates the next observation
\(\mathbf o_{t+1}\).

CoINA follows the differentiable off-policy actor--critic
procedure in~\cite{hsu2026sdac}; the main difference is
the distributed integration of the domain-local communication
modules. Accordingly, the actor parameters additionally include
\(\{\mathcal E_{\phi_u},\Gamma_{\psi_u}\}_{u\in V_s}\) and the
trainable value matrix \(\mathbf V\). Replay storage is logically
partitioned across the orchestration entities: the NFVO stores
the request, relaxed action, reward, next request, and terminal
indicator, while domain \(u\) stores
\(\mathbf S_u(t)\) and \(\mathbf S_u(t+1)\) under the same
transition identifier. During each update, the domains
recompute their communication logits from the sampled requests
and locally retained private states. The critic architecture,
target networks, policy losses, and logit perturbation follow~\cite{hsu2026sdac} and are therefore omitted for brevity.

\subsection{Expressiveness of Trainable Values}
\label{subsec:trainable_value_expressiveness}
The use of state-independent trainable values is critical to
CoINA's privacy advantage, but it raises a natural question:
whether replacing conventional state-dependent value projections
limits the expressive power of the attention output. We next show
that, under suitable conditions, the same output can be recovered
by encoding the required state dependence entirely through the
communication logits. Let
\begin{equation}
    \boldsymbol{\kappa}(t)
    =
    \bigl(\mathbf k_u(t)\bigr)_{u\in V_s}
\end{equation}
denote the tuple of private domain-state tokens defined in
Section~\ref{sec:method}. For VNF \(v_i\), define the joint
attention input as
\begin{equation}
    \boldsymbol{\zeta}_i(t)
    =
    \left(
        \mathbf q_i^t,\boldsymbol{\kappa}(t)
    \right),
\end{equation}
where \(\mathbf q_i^t\) is the request query and
\(\mathbf k_u(t)\) is retained locally by domain \(u\).

A conventional attention layer represents the private state
through both its attention weights and state-dependent values:
\begin{equation}
    \mathbf y_{\mathrm{std},i}
    \left(\boldsymbol{\zeta}_i(t)\right)
    =
    \sum_{u\in V_s}
    \alpha^{\mathrm{std}}_{i,u}
    \left(\boldsymbol{\zeta}_i(t)\right)
    \mathbf W_{V,u}\mathbf k_u(t),
    \label{eq:standard_attention_output}
\end{equation}
where \(\mathbf W_{V,u}\) maps the state token of domain \(u\)
to the common value dimension \(d_v\).

CoINA instead uses state-independent trainable values and conveys
the private-state dependence through the communication logits.
Its communication context for VNF \(v_i\) is
\begin{equation}
\begin{split}
    \mathbf c_i(t)
    &=
    \sum_{u\in V_s}
    a_{i,u}(t)\mathbf v_u,\\
    a_{i,u}(t)
    &=
    \frac{\exp\!\left(\lambda_{i,u}(t)\right)}
    {\sum_{u'\in V_s}
     \exp\!\left(\lambda_{i,u'}(t)\right)},
\end{split}
\label{eq:coina_attention_output}
\end{equation}
where \(\mathbf v_u\in\mathbb R^{d_v}\) is the trainable value
associated with domain \(u\), and \(\lambda_{i,u}(t)\) is the
domain-local attention logit in Eq.~\eqref{eq:communication_logit_general}.
\begin{proposition}
Let
\(
\mathbf y_{\mathrm{std},i}:\mathcal Z\rightarrow\mathbb R^{d_v}
\)
be continuous over a compact input space \(\mathcal Z\).
Suppose that the output set
\[
\left\{
\mathbf y_{\mathrm{std},i}(\boldsymbol{\zeta})
:
\boldsymbol{\zeta}\in\mathcal Z
\right\}
\]
is contained in the interior of the convex hull of
\(\{\mathbf v_u\}_{u=1}^{m}\), and that one corresponding set
of positive convex weights is realizable as a softmax of the
domain-local scorers. Then there exist parameter settings
\(\{\psi_u^\star\}_{u=1}^{m}\) such that
\begin{equation}
\mathbf c_i(t)
=
\mathbf y_{\mathrm{std},i}
\bigl(\boldsymbol{\zeta}_i(t)\bigr),
\qquad
\forall\boldsymbol{\zeta}_i(t)\in\mathcal Z.
\end{equation}
\end{proposition}

\begin{proof}
Under the convex-hull condition, every
\(\mathbf y_{\mathrm{std},i}(\boldsymbol{\zeta})\)
admits strictly positive convex weights
\(\{b_u(\boldsymbol{\zeta})\}_{u=1}^{m}\) satisfying
\begin{equation}
\mathbf y_{\mathrm{std},i}(\boldsymbol{\zeta})
=
\sum_{u=1}^{m}
b_u(\boldsymbol{\zeta})\mathbf v_u,
\quad
b_u(\boldsymbol{\zeta})>0,
\quad
\sum_{u=1}^{m}b_u(\boldsymbol{\zeta})=1.
\label{eq:convex_weights}
\end{equation}
By the domain-local realizability assumption, there exist
parameter settings \(\{\psi_u^\star\}_{u=1}^{m}\) such that
\begin{equation}
b_u(\boldsymbol{\zeta})
=
\frac{
\exp\!\left(
\Gamma_{\psi_u^\star}(\mathbf q_i,\mathbf k_u)
\right)
}{
\sum_{u'=1}^{m}
\exp\!\left(
\Gamma_{\psi_{u'}^\star}(\mathbf q_i,\mathbf k_{u'})
\right)
}.
\end{equation}
Using \(\{\psi_u^\star\}_{u=1}^{m}\) in the domain-local logits
defined in Eq.~\eqref{eq:communication_logit_general}, the resulting softmax weights satisfy
\[
a_{i,u}(t)
=
b_u\bigl(\boldsymbol{\zeta}_i(t)\bigr).
\]
Therefore,
\begin{equation}
\mathbf c_i(t)
=
\sum_{u=1}^{m}
a_{i,u}(t)\mathbf v_u \\
=
\sum_{u=1}^{m}
b_u\bigl(\boldsymbol{\zeta}_i(t)\bigr)\mathbf v_u \\
=
\mathbf y_{\mathrm{std},i}
\bigl(\boldsymbol{\zeta}_i(t)\bigr).
\end{equation}
\end{proof}

The proposition shows that state-independent trainable values do
not inherently reduce output-level expressiveness, provided that
(i) their convex hull contains the target output set and (ii) the
required mixture weights are realizable by the domain-local
scorers. Notably, the first condition can be satisfied by a
sufficiently large and properly positioned value dictionary, while the second condition is plausible when sufficiently expressive scorers can approximate continuous local logit mappings on compact input spaces. However, such a local
realization is not guaranteed for arbitrary target weights, and
gradient-based training may not recover the required parameters.

%% file: sections/05_evaluation.tex
\section{Performance Evaluation}
\label{sec:evaluation}

\subsection{Experimental Setup}

\begin{figure}[h]
    \centering
    \begin{subfigure}[b]{0.2\textwidth}
        \centering
        \includegraphics[width=0.8\textwidth]{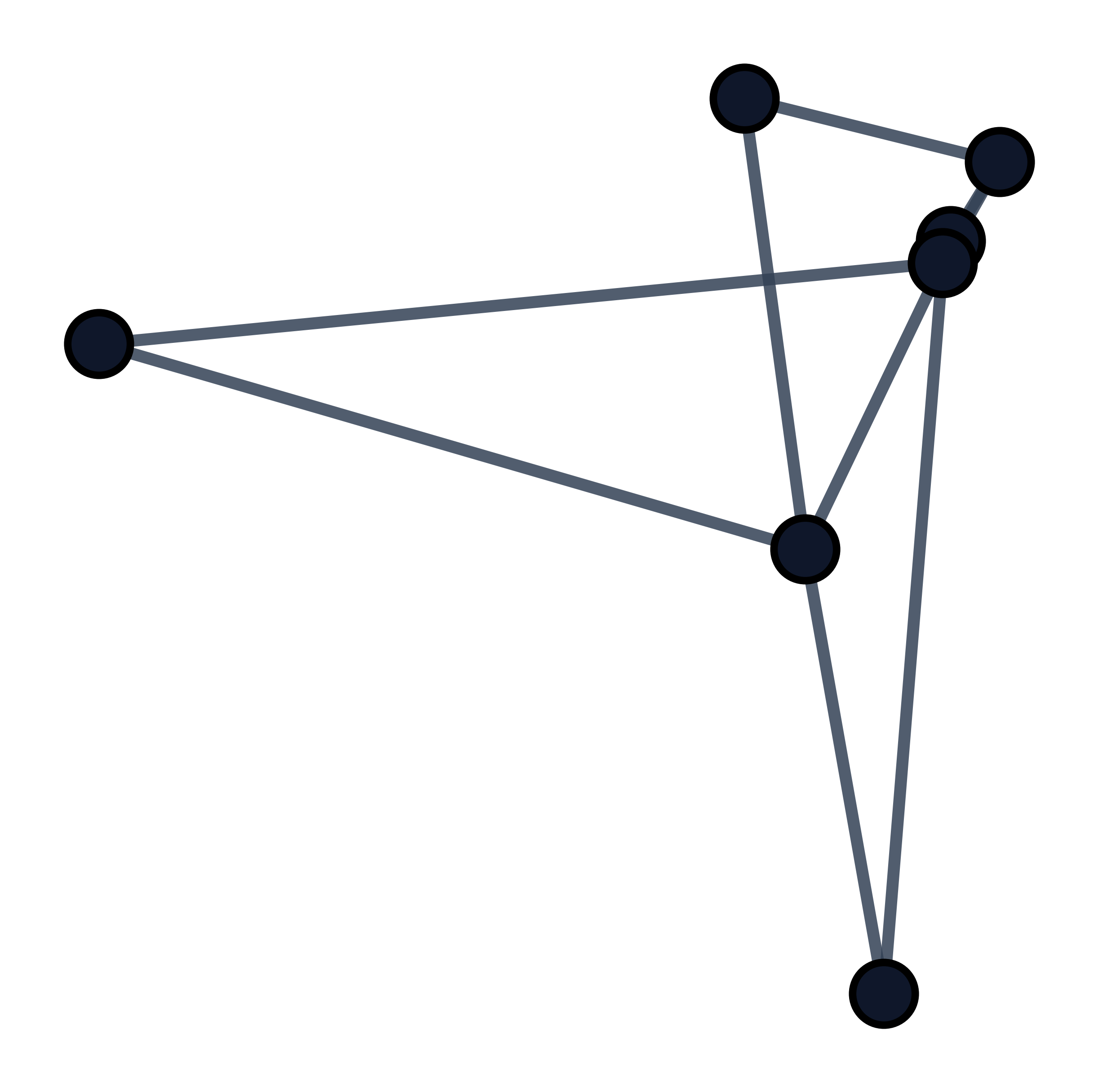}
        \vspace{0.3cm}
        
        \caption{Netrail}
        \label{fig:netrail}
    \end{subfigure}
    \qquad
    \begin{subfigure}[b]{0.2\textwidth}
        \centering
        \includegraphics[width=0.8\textwidth]{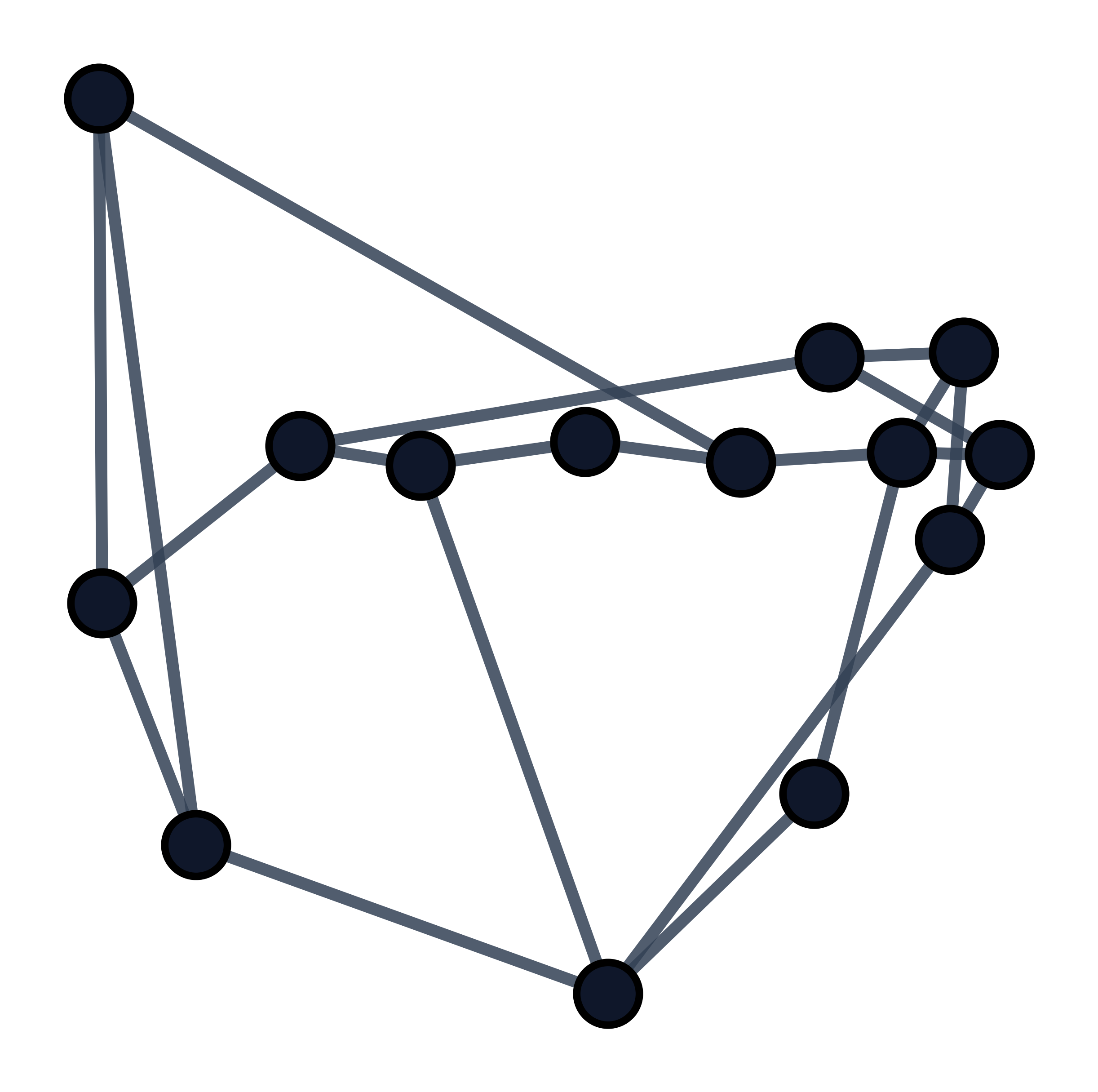}
        \vspace{0.3cm}
        
        
        \caption{Nobel-US}
        \label{fig:nobel_us}
    \end{subfigure}
    
\caption{Real-world substrate topologies used in the evaluation.}
    \label{fig:network_comparison}
    \vspace{-2mm}
\end{figure}

We extend the simulation environment used in~\cite{hsu2026sdac, pentelas2023marl}. Each episode contains \(10{,}000\) linear SFC
requests. The chain length is sampled uniformly from $2$ to $10$
VNFs, and each VNF requests between \(5\%\) and \(20\%\) of a
compute node's CPU capacity. Requests follow a Poisson arrival
process with mean rate \(\lambda=0.05\), modulated by a
sinusoidal load profile. Service lifetimes are
exponentially distributed with mean \(1{,}000\) time units, while
the latency SLA is sampled uniformly from \([3,5]\) unit-hops. Source and destination domains are selected independently for each request.
Each domain contains a heterogeneous number of compute nodes
sampled from $10$ to $30$, with initial load sampled uniformly from \(30\%\) to \(70\%\).
The private state of domain \(u\) is the vector of remaining node-level CPU capacities.
In addition, we adopt real-world network topologies obtained from
TopoHub\footnote{https://www.topohub.org/} as the substrate networks~\cite{topohub}. Specifically, \emph{Netrail}~\cite{6027859}
contains $7$ domains and \emph{Nobel-US}~\cite{https://doi.org/10.1002/net.20371} contains $14$ domains, as shown in Fig.~\ref{fig:network_comparison}.
Unless otherwise stated, the main results use Nobel-US, while Netrail is used to examine the scalability. Inter-domain routes are computed using shortest paths on number of hops. 

Training otherwise follows SDAC, including off-policy
actor--critic updates, target networks, replay, and logit
perturbation. All methods are trained and tested on identical
request traces for each seed. Hyperparameters are selected using
the validation topology and then fixed for all reported tests.
Table~\ref{tab:exp_parameters} summarizes the principal settings.

\begin{table}[t]
    \centering
    \caption{Experimental parameters.}
    \label{tab:exp_parameters}
    \footnotesize
    \setlength{\tabcolsep}{3pt}
    \begin{tabular}{p{0.47\columnwidth}p{0.43\columnwidth}}
        \hline
        \textbf{Parameter} & \textbf{Setting} \\
        \hline
        Requests per episode & \(10{,}000\) \\
        SFC length & \(\sim \mathcal{U}[2, 10]\) \\
        VNF CPU demand & \(\sim \mathcal{U}[5\%, 20\%]\) \\
        Mean arrival rate & \(\lambda=0.05\) \\
        Mean service lifetime & \(1{,}000\) time units \\
        Latency SLA & \(\sim \mathcal{U}[3, 5]\) hops\\
        Substrate topologies & Netrail (7), Nobel-US (14) \\
        Nodes per domain & \(\sim \mathcal{U}[10, 30]\) \\
        Initial CPU load & \(\sim \mathcal{U}[30\%, 70\%]\) \\
        Training episodes & 15 \\
        Replay-buffer size & \(10^6\) \\
        Mini-batch size & 256 \\
        Learning rate & $\eta_{a}=10^{-5}$, $\eta_{c}=10^{-4}$\\
        Discount factor & \(\gamma=0.99\) \\
        Training/test runs & $10$ \\
        \hline
    \end{tabular}
    \vspace{-4mm}
\end{table}

\subsection{Baselines and Metrics}

We compare the proposed CoINA against two state-of-the-art deep reinforcement learning (DRL) baselines and one full-information reference intended to approximate the achievable performance ceiling:

\vspace{0.5mm} \noindent \textbf{SDAC} is the original SDAC policy~\cite{hsu2026sdac} operating on aggregated remaining capacity per domain. It represents the state of the art under coarse substrate visibility for SFCP~\cite{WANG2026112131, luong2026transformer}.

\vspace{0.5mm} \noindent \textbf{AucMARL} is an auction-based MARL baseline~\cite{dalgkitsis2021schema, pentelas2023marl}. Each domain
uses an independently learned policy to generate a continuous
bid indicating its willingness to accept each VNF, and the NFVO
resolves the bids into partitioning decisions. Among the
auction-based variants considered in our preliminary experiments, the agent based on A2C~\cite{mnih2016asynchronous} achieved the best performance and is therefore used as the baseline.

\vspace{0.5mm} \noindent \textbf{CoINA-FI} is the full-information, high-disclosure variant used as a performance reference. Each domain computes and
transmits a high-dimensional state-dependent representation, which is processed through conventional cross-attention. 
Because it provides the NFVO with
the richest substrate information,
it is expected to achieve the strongest acceptance performance,
although it is not a strict mathematical upper bound.
This corresponds to a \textit{split-learning-style} realization.

Our primary performance metric is the \textit{average acceptance rate}~\cite{11037033}. We track \textit{learning curves} on testing data at the end of every episode, while \textit{privacy} is evaluated by attempting node-level state reconstruction.
We consider an inference-time honest-but-curious NFVO that observes
all exchanged messages and orchestrator-side model parameters, but
cannot access domain-local states. Let \(\mathbf y_u(t)\) denote the method-dependent representation observed by the NFVO: scalar logits for CoINA, and smashed features for CoINA-FI, and bids for AucMARL. We consider two types of
attacks.

\vspace{0.5mm}
\noindent
\textbf{Optimization-based reconstruction}~\cite{7299155}
assumes that the attacker knows the state-to-message mapping
\(h_u(\cdot;\mathbf Q_t)\) and observes the request queries. It
reconstructs the private state by solving
\begin{equation}
\begin{split}
    \widehat{\mathbf S}_u(t)
    =
    \arg\min_{\mathbf S\in\mathcal S_u}
    \bigl\|
      h_u(\mathbf S;\mathbf Q_t)-\mathbf y_u(t)
    \bigr\|_1,
\end{split}
\label{eq:optimization_attack}
\end{equation}
using gradient-based optimization.

\vspace{0.5mm}
\noindent
\textbf{Learning-based reconstruction}~\cite{7780891}
assumes that the attacker has access to a historical dataset
\(\mathcal D_A=\{(\mathbf y^{(j)},\mathbf Q^{(j)},
\mathbf S^{(j)})\}_{j=1}^{N_A}\).
The attacker trains a decoder \(D_\omega\) according to
\begin{equation}
    \omega^\star
    =
    \arg\min_\omega
    \frac{1}{N_A}
    \sum_{j=1}^{N_A}
    \left\|
      D_\omega(\mathbf y^{(j)},\mathbf Q^{(j)})
      -\mathbf S^{(j)}
    \right\|_1 .
    \label{eq:learning_attack}
\end{equation}
Once trained, the decoder \(D_{\omega^\star}\) directly maps
an observed domain message \(\mathbf y\) and its corresponding
request queries \(\mathbf Q\) to a reconstructed private state
\(\widehat{\mathbf S}\). In our implementation, \(D_{\omega^\star}\) is an MLP with two hidden layers and ReLU activations.

For both attacks, reconstruction leakage is measured using the
Mean Absolute Error (MAE) between $\widehat{\mathbf S}$ and $\mathbf S$.
MAE is used because it is less sensitive to a small number of unusually
large reconstruction errors than squared-error metrics. A higher reconstruction MAE indicates stronger resistance to the attack. The threat model follows the reconstruction setting discussed in
Section~\ref{sec:method}~\cite{pasquini2021tiger,xu2024fora}.

\subsection{Average Acceptance Rate}

\begin{figure*}[ht!]
    \centering
    \subfloat[
        Average acceptance rate on Netrail and Nobel-US.
        \label{fig:overall_acceptance}
    ]{
        \includegraphics[
            trim=0 60pt 0 30pt, clip,
    width=0.485\textwidth
        ]{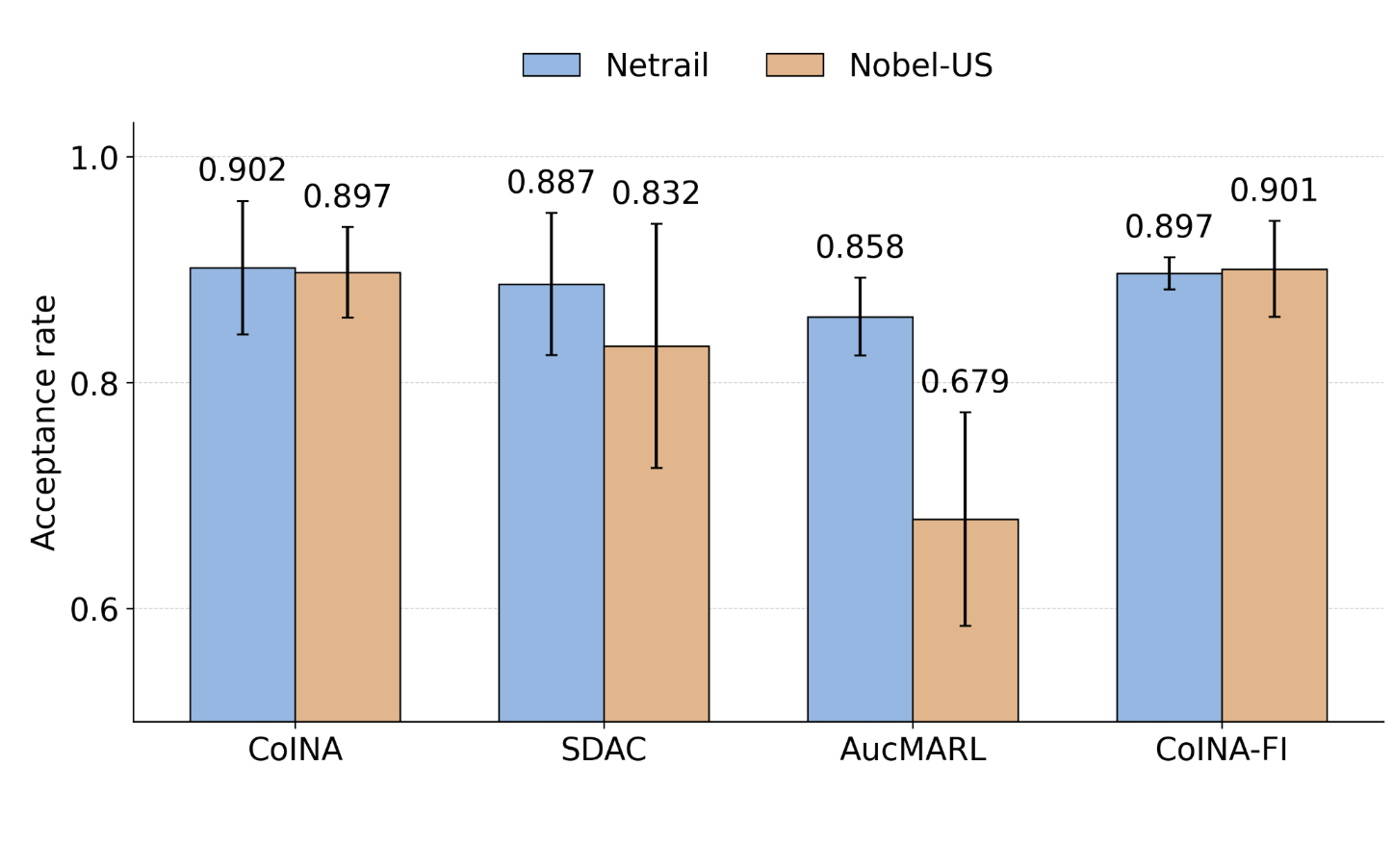}
    }
    \hfill
    \subfloat[
        Average acceptance rate over the episodes
        on Nobel-US.
        \label{fig:overall_learning}
    ]{
        \includegraphics[
            trim=0 65pt 0 30pt, clip,
    width=0.485\textwidth
        ]{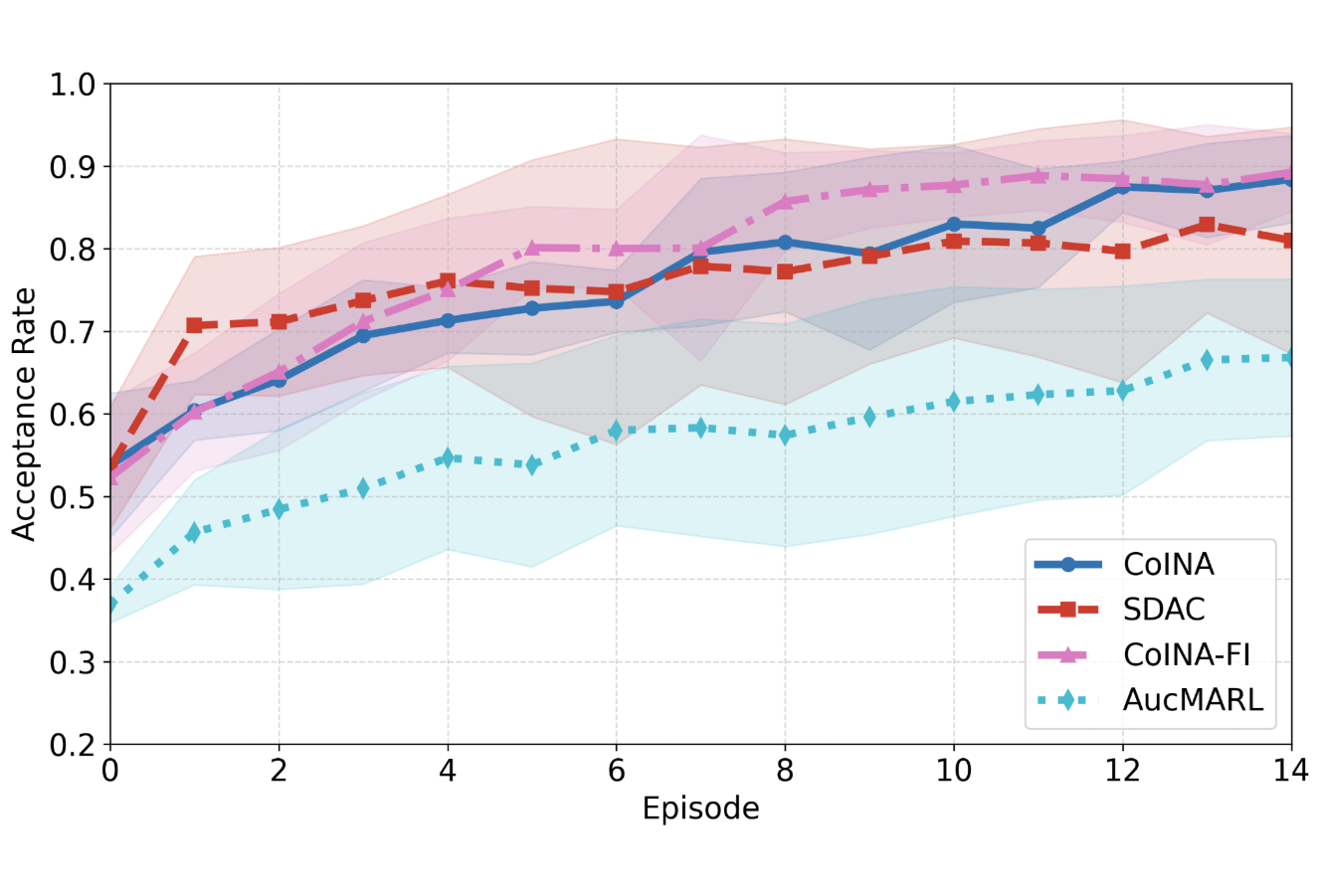}
    }
    \caption{
        Overall service-acceptance performance.
        Shaded regions indicate variability across independent runs.
    }
    \label{fig:overall_performance}
\end{figure*}

Fig.~\ref{fig:overall_performance} compares the service
acceptance performance of the evaluated approaches.
As shown in Fig.~\ref{fig:overall_acceptance}, all methods
perform relatively well on the smaller 7-domain Netrail
topology. CoINA achieves the highest mean acceptance rate of
$90.18\%$, compared with $89.68\%$ for CoINA-FI,
$88.72\%$ for SDAC, and $85.82\%$ for AucMARL.
The resulting improvements over SDAC and AucMARL are
$1.46$ and $4.36$ percentage points, respectively.
The difference between CoINA and CoINA-FI is small relative to the observed overall variation, indicating comparable performance on
the smaller topology.

The advantage of CoINA becomes more pronounced
on the 14-domain Nobel-US topology. CoINA maintains an
acceptance rate of $89.74\%$, which is only $0.32$ percentage points below the full-information reference CoINA-FI at
$90.06\%$. In contrast, SDAC and AucMARL decrease to
$83.24\%$ and $67.90\%$, respectively. CoINA therefore
outperforms SDAC by $6.50$ and AucMARL
by $21.84$ percentage points. Moreover, CoINA exhibits a
standard deviation of $0.04$, comparable to that of CoINA-FI and substantially lower than the $0.11$ and $0.09$ observed for SDAC and AucMARL, respectively.

These results indicate that the performance cost of limited
domain information increases as the number of participating
domains grows. Aggregated capacity information becomes less
effective at representing the larger and more heterogeneous
decision space, while independently generated auction bids
provide insufficient information for jointly coordinating all
VNF assignments. In contrast, CoINA's request-conditioned
communication logits preserve the domain information needed
for the current SFC decision, allowing it to remain close to
the full-information reference as the orchestration problem
scales.

Fig.~\ref{fig:overall_learning} further shows the learning
progression on Nobel-US. CoINA improves steadily throughout
training and eventually reaches the same high-performance
region as CoINA-FI. CoINA-FI improves more rapidly during
the intermediate training episodes, which is expected because
its high-dimensional state-dependent representation provides
the NFVO with richer substrate information. Nevertheless,
CoINA closes this gap in the later episodes despite exposing
only scalar compatibility logits. SDAC improves faster in the early stages, likely because its aggregated state representation is less noisy and easier to optimize, but it later converges to a lower acceptance level due to its limited visibility of node-level states. AucMARL remains substantially
below the other methods.

\subsection{Privacy--Performance Trade-off}
\label{subsec:privacy_performance}

For the split-learning realization of CoINA-FI, we vary only the
domain-side encoder while keeping the remaining architecture
fixed: a linear projection (SL-Linear), a
one-hidden-layer MLP (SL-MLP1), and a
two-hidden-layer MLP (SL-MLP2). Increasing the encoder
complexity produces more abstract representations that are
harder to invert, but may also discard decision-relevant
information and reduce performance.

\begin{table}[h]
    \centering
    \caption{Privacy--performance comparison on Nobel-US.
    }
    \label{tab:privacy_performance}
    \begin{tabular}{lcccc}
        \hline
        \textbf{Metric}
        & \textbf{CoINA}
        & \textbf{SL-Linear}
        & \textbf{SL-MLP1}
        & \textbf{SL-MLP2}
        \\
        \hline
        Accept. rate ($\uparrow$)
        & 0.89
        & \textbf{0.90}
        & 0.88
        & 0.85
        \\
        MAE-L ($\uparrow$)
        & \textbf{0.25}
        & 0.01
        & 0.03
        & 0.06
        \\
        MAE-O ($\uparrow$)
        & \textbf{0.15}
        & 0.08
        & 0.11
        & 0.12
        \\
        \hline
    \end{tabular}
\end{table}

Table~\ref{tab:privacy_performance} shows that CoINA provides
the strongest resistance to both reconstruction attacks while
maintaining near-full-information performance. Its acceptance
rate is only marginally below SL-Linear, while its learning-based MAE (MAE-L) increases from $0.01$ to $0.25$ and its optimization-based MAE (MAE-O) increases from $0.08$ to $0.15$.
Among the SL variants, increasing the encoder depth
improves reconstruction resistance but progressively reduces
acceptance.

\subsection{Ablation Study}
\label{subsec:ablation}
We ablate the design of the request--state scoring function
\(\Gamma_{\psi_u}\) by replacing the default MLP scorer with
several similarity-based and linear alternatives, while keeping
the remainder of CoINA unchanged.
The evaluated functions are summarized in Table~\ref{tab:score_functions}.
\begin{table}[h]
    \centering
    \caption{CoINA scoring-function ablations.}
    \label{tab:score_functions}
    \footnotesize
    \setlength{\tabcolsep}{2.5pt}
    \begin{tabular}{lp{0.66\columnwidth}}
        \hline
        \textbf{Variant} & \textbf{Attention logit} \(\lambda_{i,u}\) \\
        \hline
        Dot~\cite{vaswani2017attention}
        & \(\overline{\mathbf q}_{i,u}^{\top}
           \overline{\mathbf k}_u/\sqrt{d_a}\) \\

        Cosine~\cite{9879380}
        & \(\tau^{-1}\overline{\mathbf q}_{i,u}^{\top}
           \overline{\mathbf k}_u/
           (\|\overline{\mathbf q}_{i,u}\|_2
            \|\overline{\mathbf k}_u\|_2+\epsilon)\) \\

        Linear~\cite{luong-etal-2015-effective}
        & \(\mathbf w_u^\top
           [\mathbf q_i;\mathbf k_u]\) \\

        Negative \(L_2\)~\cite{snell2017prototypical}
        & \(-\|
           \overline{\mathbf q}_{i,u}
           -\overline{\mathbf k}_u
           \|_2^2\) \\

        MLP~\cite{luong-etal-2015-effective}
        & Two-hidden-layer MLP in
          Eq.~\eqref{eq:communication_logit} \\
        \hline
    \end{tabular}
    \vspace{-3mm}
\end{table}
Table~\ref{tab:scoring_ablation} shows that the MLP scorer
substantially outperforms all similarity-based and linear alternatives, at the cost of higher computational complexity. In conventional cross-attention, scaled-dot scoring is effective because the query and key typically represent tokens embedded in a shared latent space and therefore possess comparable
semantic structure. 
In CoINA, however, the query represents an
SFC requirement, whereas the key represents a private substrate
state. These inputs are heterogeneous in both meaning and
structure, so a simple linear similarity measure is insufficient
to capture their decision-relevant relationship.
\begin{table}[h]
    \centering
    \caption{Ablation of the scoring function.
    For brevity,
    \(d_k\) denotes \(d_{k,u}\), and \(d_a\) denotes the common projection dimension.
    }
    \label{tab:scoring_ablation}
    \footnotesize
    \setlength{\tabcolsep}{2.5pt}
    \begin{tabular}{lccccc}
        \hline
        \textbf{Metric}
        & \textbf{MLP}
        & \textbf{Dot}
        & \textbf{Cosine}
        & \textbf{Linear}
        & \textbf{Neg. \(L_2\)}
        \\
        \hline
        Accept. rate ($\uparrow$)
        & \textbf{0.89}
        & 0.81
        & 0.78
        & 0.81
        & 0.80
        \\
        Complexity \(\mathcal O(\cdot)\)
        & \(d_a(d_q+d_k)+d_a^2\)
        & \(d_a\)
        & \(d_a\)
        & \(d_q+d_k\)
        & \(d_a\)
        \\
        \hline
    \end{tabular}
\end{table}

%% file: sections/06_conclusion.tex
\section{Conclusion}
\label{sec:conclusion}

This paper introduced CoINA, a communication-native attention
architecture for privacy-aware multi-domain SFCP. Rather than sharing
raw infrastructure states or high-dimensional intermediate
representations, each domain locally evaluates request queries against
its private state and returns only scalar attention logits. These
request-conditioned signals are then incorporated into a
sequence-aware actor--critic policy that jointly determines the
VNF-to-domain assignments.

Experiments on real-world network topologies show that CoINA retains nearly all of the performance benefit of detailed domain information while substantially limiting private-state exposure. 
In particular, CoINA achieves an average acceptance rate of
$89.74\%$, only $0.32$ percentage points below the
full-information, high-disclosure reference. At the same time,
it increases the resistance against reconstruction attacks by
$87.5\%$ relative to this reference.
Furthermore, the ablation study confirms that a nonlinear request--state scorer is essential for capturing the complex relationship between heterogeneous SFC requirements and private substrate conditions.

Overall, the results demonstrate that communication can be designed as
an integral component of the orchestration policy rather than as an
external information-sharing mechanism. By embedding request-conditioned communication directly into the attention mechanism, CoINA selectively extracts decision-relevant information while achieving a favorable balance between orchestration performance and private-state exposure. Future work will investigate formal privacy mechanisms, leakage across repeated interactions, and extensions to multi-resource and topology-aware domain states.